\documentclass{article}

\usepackage[creativeai, final]{neurips_2026}

\usepackage[utf8]{inputenc}
\usepackage[T1]{fontenc}
\usepackage{hyperref}
\usepackage{url}
\usepackage{booktabs}
\usepackage{amsfonts}
\usepackage{nicefrac}
\usepackage{microtype}
\usepackage{xcolor}
\usepackage{graphicx}

\title{Everyone's a Director: \emph{A Trip to the Moon},\\ recreated by 4.8 Million Votes}

\author{%
  Mehul Agarwal \\
  Koyal AI Inc.\\
  \texttt{mehul@koyal.ai} \\
  \And
  Gauri Agarwal \\
  Koyal AI Inc.\\
  \texttt{gauri@koyal.ai} \\
  \And
  Aryaman Jain \\
  Koyal AI Inc.\\
  \texttt{aryaman@koyal.ai} \\
  \And
  Jean Oh \\
  Carnegie Mellon University\\
  \texttt{jeanoh@cmu.edu} \\
}

\begin{document}

\maketitle

\begin{abstract}
We re-create Georges M\'eli\`es' \emph{Le Voyage dans la Lune} (1902), the first science-fiction film, as two complete short films in which every aesthetic decision is delegated to a human preference ranking. The production runs on FilmArena \citep{jain2026critic}, our live, task-specific preference leaderboard in which over 4.8 million blind pairwise votes rank 55 generative image and video models across 24 production tasks. For each of the film's fourteen tableaux, a classifier decides what kind of shot it is, and the leaderboard decides which model has earned the right to make it. Version~1 animates human-staged reference frames with each task's top-ranked video model; Version~2 withholds all reference imagery, reconstructing every set, character, and motion from language alone through ranked image and video models. The model behind every shot is chosen by millions of voters who never knew they were directing a film. 
\end{abstract}

\section{Description of the Work}

\begin{figure}[t]
  \centering
  \includegraphics[width=0.62\linewidth]{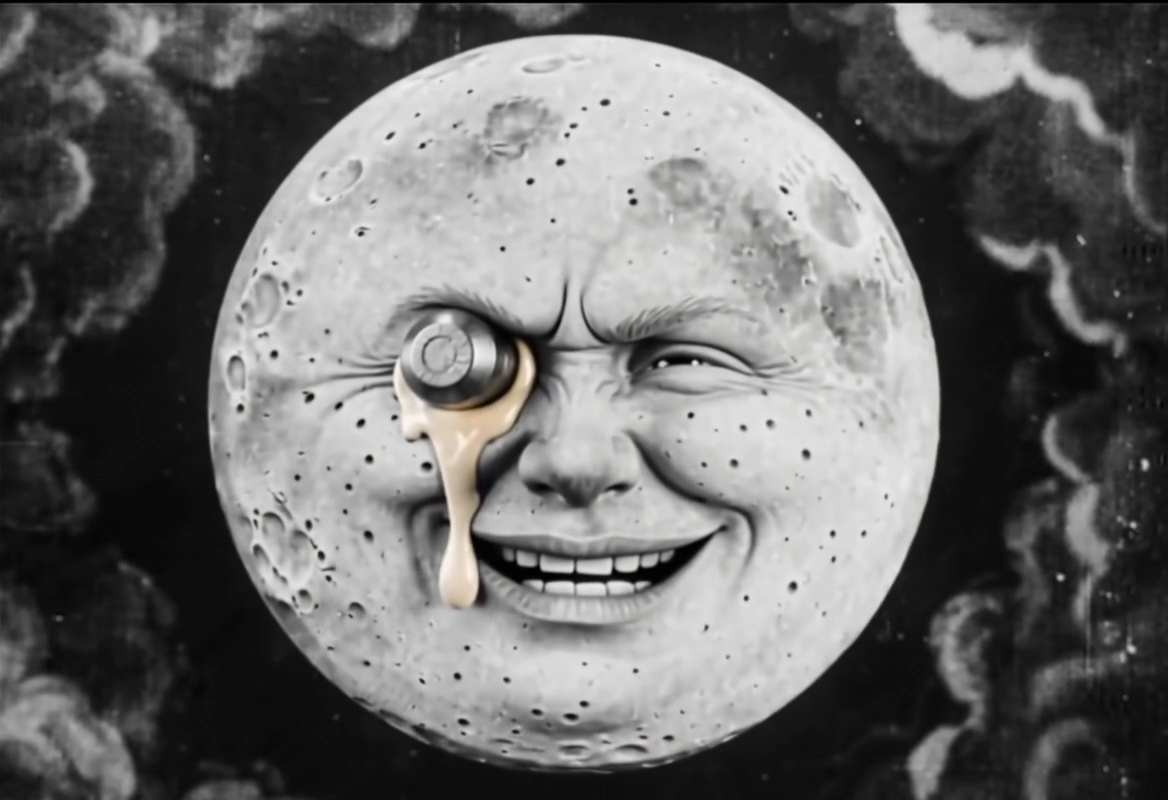}
  \caption{The capsule strikes the Moon's eye (Version~1). A human-staged frame after M\'eli\`es' most famous image, animated by the model that 4.8 million votes ranked first for this kind of shot.}
  \label{fig:moon}
\end{figure}

\emph{Everyone's a Director} consists of two $\sim$70-second films, each re-staging the fourteen tableaux of \emph{Le Voyage dans la Lune}~\citep{melies1902}: the Congress of astronomers, the cannon launch, the capsule striking the Moon's eye (Figure~\ref{fig:moon}), the Selenite battle, the splashdown, the victory parade. The two films are identical in script, shot list, timing, and staging. What differs is where creative agency sits in their making, and in both, that seat is occupied not by a person but by a \textbf{human preference ranking}.

The production apparatus is \textbf{FilmArena}~\citep{jain2026critic}, our live, task-specific human preference leaderboard for visual generation models: 55 image and video models ranked across 24 real-world production tasks (multi-character interaction, high movement, world building; adding elements, lighting, expressions, \ldots), stratified by visual style (realistic/animated), from over 4.8 million blind pairwise votes aggregated with the Bradley--Terry model~\citep{bradley1952}. Each vote is cast under a single named criterion, and rankings update weekly. In the companion paper this apparatus is an evaluation instrument; in this artwork it is given \emph{executive power}. For every shot, FilmArena's vision-language classifier decides what kind of shot it is, and the task-specific ranking decides which model makes it: an agentic, human-preference-driven router in the director's chair. The authors wrote the screenplay, the shot prompts, and the routing policy, then declined to make any aesthetic decision inside them. The votes direct the film.

\textbf{Version 1: the crowd directs the motion.} Each shot begins from a reference frame of a faithful human-made restaging, visible only to the human prompter and never to any model. The frame is animated by the \#1-ranked video model for the shot's auto-classified style and task (PixVerse~C1 on thirteen shots; Grok~Imagine on one, following a model refusal discussed in \S\ref{sec:agency}). Human visual authorship persists in the still image; everything that \emph{moves} is the electorate's first choice.

\textbf{Version 2: language is the only inheritance.} All reference imagery is withheld: no model may ever see M\'eli\`es' film. Each set is generated from text by the top-ranked scene-building image model; characters are added by an image-edit step that FilmArena's edit classifier routes to the top-ranked model of the edit task it infers; the finished still is animated by the shot's \#1 video model. Every visual fact: the statue's Latin inscription, the capsule in the Moon's eye, must be reconstructed from words, model memory, and ranked taste.

Across the production, AI acts in three deliberately separated capacities: \emph{generative} (the image and video diffusion models that make every picture and motion), \emph{evaluative} (the leaderboard: latent skill scores over millions of criterion-specific votes and acting as a live casting director), and \emph{deliberative} (the classifiers performing the director's breakdown, deciding what each shot is about and therefore whose ranking governs it). The humans retain script, prompt language, routing policy, and final assembly, the roles M\'eli\`es could not delegate in 1902. 

\section{How the Work Addresses the Theme of Agency}
\label{sec:agency}

\textbf{The ranking is the agency.} The companion paper's title is literal: on FilmArena, \emph{everyone is a critic}: millions of anonymous votes constitute a continuously updated, task-resolved model of taste. This artwork asks what happens when that critic is promoted to \emph{director}. Every aesthetic decision in both films traces to an aggregate of strangers who never met, never saw this film, and never knew they were making one: they voted on benchmark prompts, and their compiled votes chose the artist for every shot. Agency here is precisely what this track describes, \emph{delegated} (from artists to apparatus), \emph{shared} (across millions of voters), \emph{redistributed} (from a director's intuition to a classifier's routing), and \emph{exercised without awareness of its exercise}. That last property sharpens the accountability question: the voters direct the film but cannot answer for it; the authors answer for it but did not direct it.

\textbf{Where agency begins and ends, made visible.} The two versions bracket the delegation from opposite sides. In Version~1, human agency persists as an \emph{image}, a staged, composed frame, and the crowd's champion controls only motion; yet motion decides what the wind does, how bodies behave, what survives the passage from stillness into time. In Version~2, human agency persists only as \emph{language}, and everything visible is authored by models, routed by classifiers, cast by votes. Watching the same tableau under both regimes lets a viewer point at any difference and ask, precisely: \emph{who did that?}

\textbf{An unstable director.} FilmArena documents frequent changes among top-ranked models and substantial rank variation across tasks and styles~\citep{jain2026critic}. Wired into production, this means the director of this film is \emph{temporary}: the same pipeline, run a month earlier or later, casts a different film, a director that is a moving average of public taste, whose identity depends on the week of the shoot. The production also caught the flattening edge of this delegation: at shoot time one model held rank \#1 in nearly every task, so ``always cast the best'' collapsed the electorate's plural, task-specific taste into a near-monoculture. A system faithfully serving aggregate preference can quietly narrow the space of possible films.

\textbf{Contested agency: the refusal.} The apparatus did not comply completely. On the \emph{Earthrise} tableau, the \#1-ranked model's content filter refused the input, a false positive on elderly astronomers watching Earth rise over painted rock, and the pipeline silently promoted the \#2 model. Version~1 thus contains one shot the electorate did not choose. We keep the seam visible rather than regenerating around it: it is the moment a model asserts agency against both authors and audience, and the moment accountability is most clearly distributed---the refusal was authored by no one, and it changed the film. What responsibility remains human in automated creative systems? Enacted rather than argued, our answer: to notice, to disclose, and to decide whether the seam stays.

\textbf{The agency of memory.} Version~2's constraint exposes a further hidden agent: the training data. Told only in words to build ``a statue of a robed man, his foot on a crescent moon, \textsc{labor omnia vincit} on the pedestal,'' the top-ranked models produce recognizably M\'eli\`es-adjacent imagery, because the 1902 film, its restorations, and a century of imitations live inside the training distributions. M\'eli\`es, ninety years dead, still steers the shot. Withholding the reference images is the experimental control that makes this normally invisible actor visible.

\section{Prior Works}

\textbf{The original attempt (1902).} \emph{Le Voyage dans la Lune} was made by Georges M\'eli\`es at his glass-house studio in Montreuil over roughly three months, an extraordinary production for its day, and among the most expensive films yet attempted. M\'eli\`es was a stage magician who treated the camera as a trick machine: hand-painted canvas backdrops staged in theatrical tableaux, the substitution splice that lets a Selenite burst into smoke when struck by an umbrella, multiple exposures for the astronomical dream, and a Moon with a human face, played by M\'eli\`es himself in one shot, struck in the eye by the capsule, an image that became cinema's first icon. Every one of these effects was an assertion of a then-new kind of agency: the claim that a film could be \emph{authored}, frame by frame, rather than recorded. Prints were hand-colored frame by frame; the film was also widely pirated, most famously by Edison's agents, an early lesson, relevant to our theme, in how quickly creative agency escapes its author.

\textbf{The re-attempt (2026).} Our re-creation keeps M\'eli\`es' shot list and theatrical grammar but replaces his workshop with a human-preference-driven agentic router: the classifier performs his script breakdown, the leaderboard performs his casting, and generative models perform his tricks, the substitution splice returns as a diffusion model's puff of smoke. Where M\'eli\`es concentrated every craft in one person, we disperse them across millions of voters, several model vendors, and an automated routing policy, and the artwork lies in observing what that dispersal does to the film.

\textbf{Our prior work.} This piece extends a line of NeurIPS Creative AI work by the authors on redistributing creative agency: \emph{Secure \& Personalized Music-to-Video Generation via CHARCHA}~\citep{agarwal2024charcha} (NeurIPS 2024 Creative AI Track) made \emph{audiences} co-creators, personalizing music videos on listeners' own faces via a liveness-based consent protocol. \emph{Everyone's a Critic}~\citep{jain2026critic} built FilmArena, the task-specific preference leaderboard whose 4.8 million votes constitute the taste model this artwork promotes to director. Where CHARCHA gave the audience agency over the \emph{content} of generated video, the present work gives the audience agency over the \emph{judgment}. 

\paragraph{Viewing.} Version 1: \url{https://filmarena-trip-to-the-moon.s3.amazonaws.com/films/a_trip_to_the_moon_v1.mp4}\\
Version 2: \url{https://filmarena-trip-to-the-moon.s3.amazonaws.com/films/a_trip_to_the_moon_v4.mp4}\\
FilmArena (live leaderboard): \url{https://filmarena.ai}

\end{document}